\documentclass[conference]{IEEEtran}
\usepackage{times}

\let\labelindent\relax
\usepackage[shortlabels]{enumitem}
\usepackage[numbers]{natbib}
\usepackage{multicol}
\usepackage[bookmarks=true]{hyperref}

\usepackage{algorithm}
\usepackage{algorithmic}

\usepackage{amssymb}
\usepackage{amsmath}
\usepackage{amssymb}
\usepackage{mathtools}
\usepackage{mathrsfs}
\usepackage{commath}
\usepackage{multirow}
\usepackage[normalem]{ulem}

\usepackage{tabularx}
\usepackage{booktabs}
\usepackage{array}

\usepackage{comment}
\usepackage{wrapfig}

\usepackage{cuted}

\usepackage{xcolor}

\usepackage{tikz}
\usetikzlibrary{automata, positioning, arrows.meta, calc}

\usepackage{amsthm}

\theoremstyle{definition}

\def\equationautorefname~#1\null{(#1)\null}
\def\sectionautorefname~#1\null{Section #1\null}
\def\subsectionautorefname~#1\null{Section #1\null}
\def\algorithmautorefname~#1\null{Algorithm #1\null}
\def\theoremautorefname~#1\null{Theorem #1\null}
\def\lemmaautorefname~#1\null{Lemma #1\null}
\def\corollaryautorefname~#1\null{Corollary #1\null}
\def\remarkautorefname~#1\null{Remark #1\null}
\def\definitionautorefname~#1\null{Definition #1\null}
\def\assumptionautorefname~#1\null{Assumption #1\null}

\begin{document}

\title{Principal Policy Refinement}

\author{\authorblockN{Inkyu Jang\authorrefmark{1},
Ian Chuang\authorrefmark{1},
Gechen Qu\authorrefmark{2}, 
Chams E. Mballo\authorrefmark{3},
Ebonye Smith\authorrefmark{1},
Jason J. Choi\authorrefmark{2}, and
Claire Tomlin\authorrefmark{1}}
\authorblockA{\authorrefmark{1}University of California, Berkeley. Email: \{janginkyu, ianc, ebonyesmith, tomlin\}@berkeley.edu}
\authorblockA{\authorrefmark{2}University of California, Los Angeles. 
Email: \{gechenqu, jjhchoi\}@g.ucla.edu}
\authorblockA{\authorrefmark{3}Dartmouth College. Email: {mballochamseddine@gmail.com}}}

\maketitle

\begin{abstract}
Robot policy refinement aims at improving a selected behavioral quality of a pretrained policy while retaining its other useful features. As excessive modifications to the policy can compromise these features, refinement is inherently subject to a tradeoff between achieving greater improvement and limiting intervention. Users may wish to explore this tradeoff at deployment time without heavy computation. Principal Policy Refinement (PPR) uses a scaled action correction field as a residual policy. This allows users to adjust the intervention magnitude through the scaling factor at deployment time without retraining. We choose the principal right singular function of the policy-to-value sensitivity operator as the correction field. This choice maximizes local improvement in the refinement objective value per unit intervention effort under user-specified metrics. We develop a data-driven method to approximate the principal direction from nominal-policy rollouts. In simulation and hardware experiments spanning humanoid control and dexterous manipulation, the learned refinements yield meaningful behavioral improvements, while largely preserving the original behavior.
\end{abstract}

\IEEEpeerreviewmaketitle

\section{Introduction}

The usefulness of a robot policy is multifaceted. A competent pretrained policy reflects a particular balance among behavioral qualities such as task performance, safety, stability and aesthetics.
Still, users may seek to adjust this balance by improving one or more of these qualities during deployment, without changing the underlying task \cite{jia2026steering, zhou2026test}.
Such adjustments inherently involve an intervention-improvement tradeoff. 
Modifications aimed at improving one behavioral quality may compromise other useful features of the pretrained policy, particularly when these modifications are substantial.
An ideal refinement should therefore produce large improvements with limited intervention.
In addition, the preferred balance between intervention and improvement is user-dependent and may become clear only after comparing the resulting behaviors at different intervention strengths.
However, retraining the policy for each adjustment would be slow and costly.

These considerations motivate the following research question:
\begin{quote}
    How can a selected aspect of a robot's behavior be improved with small changes to its pretrained policy, while allowing the user to adjust the degree of refinement without retraining?
\end{quote}
In this work, we present \textbf{Principal Policy Refinement (PPR)}.
PPR uses a scaled action correction field as a residual policy.
The scaling factor serves as a tunable knob that allows the user to navigate the intervention-improvement tradeoff at deployment without retraining.
The effect of small interventions is described through a linear sensitivity operator that maps action correction fields to first-order changes in the value function for the refinement objective.
PPR uses its principal right singular function as the action correction field to achieve maximum local refinement efficiency under the user-specified metrics, with the direction chosen to yield a nonnegative first-order value response.
The principal direction is approximated from nominal-policy rollouts only, using the rank-one variational objective of Neural Singular Value Decomposition (SVD) \cite{ryu2024operator}.
This allows a single dataset to be reused for different refinement objectives.

We evaluate the resulting tradeoffs and the effect of refinement on original task performance in simulation and on hardware, spanning quadruped walking, humanoid dancing, and dexterous in-hand manipulation.
The learned refinement directions remain effective beyond the infinitesimal regime, producing meaningful behavioral changes while largely retaining the intended motions of the reference policies.

\section{Related Work}

A straightforward approach to policy refinement is to directly adjust the policy parameters with reinforcement learning (RL) \cite{rajeswaran2018learning, ren2025diffusion}.
Alternatively, residual policy learning keeps the nominal policy fixed and learns additive corrections to its actions \cite{johannink2019residual, yuan2025policy}.
The latter makes each intervention explicit in the action space, allowing the magnitude of policy modification to be more directly measured and penalized.
To avoid costly additional rollouts under the refined policy, the residual policy can be trained on a fixed dataset using offline RL \cite{kostrikov2022offline, kumar2020conservative, park2025flow}.

Several residual policy learning methods address the intervention-improvement tradeoff by either employing a penalty term alongside the refinement objective to limit excessive corrections \cite{qu2026ressafe, zhang2025motion} or minimizing correction magnitude subject to a prescribed return threshold \cite{schaff2020residual}.
The penalty weight or the return threshold determines the balance between correction and improvement sought during training.
However, adjusting this balance generally requires retraining the residual policy, which can be costly in robotics, even in the offline setting.

Close to PPR, \cite[Section 5.4]{park2024value} and \cite{zhou2026test} use scaled Q function gradients to correct nominal actions or guide their generation, allowing the intervention magnitude to be adjusted at deployment without retraining.
At a given state-action pair, the gradient of the Q function gives the direction of steepest local ascent under the Euclidean metric in action space.
However, this pointwise optimality does not necessarily translate into maximum refinement efficiency when intervention effort is measured over an entire trajectory.
PPR instead measures intervention effort over the state visitation distribution, and evaluates the magnitude of the resulting value response over the initial state distribution.
Both quantities are measured under user-specified metrics.
Various metrics for measuring policy modifications have also been studied in RL \cite{kakade2001natural, lever2015modelling, pfau2025wasserstein}.

\section{Principal Policy Refinement}

\subsection{Problem Formulation}
We consider a discrete-time Markov dynamics model described by a 3-tuple $(\mathcal{S},\mathcal{A},P)$, where $\mathcal{S}$ and $\mathcal{A} = \mathbb{R}^m$ are state and action spaces, and $P$ is the transition probability that describes the probability distribution of the next state.
The dynamics are written as follows:
\begin{equation}
    s_{t+1} \sim P(\cdot | s_t, a_t),
\end{equation}
where $s_t \in \mathcal{S}$, $a_t \in \mathcal{A}$ are the state and action at time $t$.
We assume that a pretrained reference policy $\pi_r$ is available.
The reference policy may be obtained through RL, imitation learning, or any other policy acquisition procedure. We do not assume access to the objective used for training the reference policy.

To enable policy refinement with adjustable intervention strength, PPR uses a scaled action correction field as a deterministic residual policy
\begin{equation}
    a_t = a_r + \Delta \pi(s) = a_r + \alpha d\pi(s),
\end{equation}
where $a_r \sim \pi_r(\cdot | s)$ is the reference action, $d\pi : \mathcal{S} \rightarrow \mathbb{R}^m$ is an action correction field, and $\alpha$ is a user-adjustable scaling factor.
Suppose that the action-correction field $d\pi$ is normalized to represent unit intervention effort, where the measure of intervention effort will be specified later. Then, the intervention effort of $\Delta\pi = \alpha d\pi$ is simply given by $|\alpha|$.
This structure separates the direction of policy refinement from its intervention magnitude. Once a refinement direction $d\pi$ is obtained, the user can adjust the intervention strength through $\alpha$ at deployment without retraining.
Indeed, even with the same intervention effort, different correction fields can yield substantially different improvements to the objective. The choice of $d\pi$ is therefore important in achieving a satisfactory intervention-improvement tradeoff.

To evaluate the improvement resulting from the intervention, let $r(s,a)$ be a bounded reward signal representing the refinement objective, with higher values indicating more favorable behavior. This reward signal can be specified by the user and need not match what the reference policy optimizes: for example, the user may use the velocity norm penalty as $r(s,a)$ to make the movement slower.
Let the refined policy be $\pi$. For a discount factor $\gamma \in (0,1)$, the state-conditioned improvement in value that $\Delta \pi$ brings can be written as
\begin{equation}
    \Delta V^{\Delta \pi} (s) = V^\pi(s) - V^{\pi_r} (s),
\end{equation}
where $V^\pi(s) = \mathbb{E}^\pi [\sum_{t=0}^\infty \gamma^t r(s_t, a_t)|s_0 = s]$ is the expected value of the state $s_0 = s$ under $\pi$, and $V^{\pi_r}(s)$ is that under $\pi_r$.
Our central goal is to identify a correction field $d\pi$ that achieves large value improvement compared to the intervention effort, as characterized by the ratio $\Delta V^{\alpha d\pi}(s) / \alpha$.

The relationship between policy modification $\Delta \pi$ and improvement $\Delta V$ is generally nonlinear, and the most efficient refinement direction may depend on the intervention strength $\alpha$.
Since the goal is to improve a selected aspect of the reference policy while retaining its other useful features, we are particularly interested in refinement directions that are effective even at small intervention magnitudes.
We therefore seek a direction that maximizes refinement efficiency \textit{locally} around the reference policy, as characterized by the limit $dV(s) \coloneqq \lim_{\alpha \rightarrow 0} \Delta V^{\alpha d\pi} (s) / \alpha$.

\subsection{Policy-to-Value Sensitivity}

If the limit $dV(s)$ exists, then the improvement $\Delta V^{\alpha d\pi}$ admits a first-order approximation
\begin{equation} \label{eq: first order Delta V}
    \Delta V^{\alpha d\pi} (s) = \alpha \cdot dV(s) + o(\alpha)
\end{equation}
as $\alpha \rightarrow 0$. In this section, we first characterize the relationship between an action correction field $d\pi$ and its first-order value response $dV$.

Let $\pi_\alpha$ denote the refined policy induced by the residual policy $\Delta \pi = \alpha d\pi$, and $Q$ and $A$ denote the action-value and advantage functions for the reference policy, respectively:
\begin{align}
    Q(s,a) &\coloneqq r(s,a) + \gamma \mathbb{E}_{s' \sim P(\cdot|s,a)} V^{\pi_r}(s'), \\
    A(s,a) &\coloneqq Q(s,a) - V^{\pi_r}(s).
\end{align}
Under appropriate regularity assumptions, the performance difference lemma and the first-order Taylor expansion in $\alpha$ give
\begin{equation} \label{eq: infinitesimal performance difference}
\begin{aligned}
    \Delta V^{\alpha d\pi}(s) & = \mathbb{E}^{\pi_\alpha} \left[\textstyle \sum_{t=0}^\infty \gamma^t A(s_t, a_t) \middle| s_0 = s\right] \\
    &= \alpha \mathbb{E}^{\pi_\alpha} \left[\textstyle \sum_{t=0}^\infty \gamma^t g(s_t) d\pi(s_t)\middle| s_0 = s\right] + o(\alpha) \\
    &= \alpha \mathbb{E}^{\pi_r} \left[\textstyle \sum_{t=0}^\infty \gamma^t g(s_t) d\pi(s_t)\middle| s_0 = s\right] + o(\alpha),
\end{aligned}
\end{equation}
where $g(s) \in \mathbb{R}^{1\times m}$ is the average advantage gradient
\begin{equation} \label{eq: advantage gradient}
\begin{aligned}
    g(s) \coloneqq \mathbb{E}_{a \sim \pi_r} \left[\partial_a A(s,a)\right]
    = \mathbb{E}_{a \sim \pi_r} \left[\partial_a Q(s,a)\right].
\end{aligned}
\end{equation}
For the last equality of \autoref{eq: infinitesimal performance difference}, the regularity assumptions ensure that replacing the discounted state occupancy under $\pi_\alpha$ with that under $\pi_r$ changes the discounted expectation of $g(s_t) d\pi(s_t)$ by $o(1)$. Since this expectation is multiplied by $\alpha$, the additional error introduced by this shift is only $o(\alpha)$ \cite{schulman2015trust}.
Combining \autoref{eq: first order Delta V} and \autoref{eq: infinitesimal performance difference} gives the map $\mathcal{L} : d\pi \mapsto dV$ written as
\begin{equation}
    (\mathcal{L} d\pi)(s) = \mathbb{E}^{\pi_r} \left[\sum_{t=0}^\infty \gamma^t g(s_t) d\pi(s_t) \middle| s_0 = s\right],
\end{equation}
which is clearly linear. Importantly, it is written as an expectation along reference-policy trajectories. This later enables one to estimate the efficiency of the correction field $d\pi$ offline, from existing reference-policy data, without collecting online rollouts of the refined policy.

\subsection{Principal Singular Mode of $\mathcal{L}$}

To identify the most efficient refinement direction, we need to quantitatively compare both the intervention effort and the magnitude of first-order value response across different correction fields.
The intervention effort measure should account for the magnitude of action corrections applied throughout a trajectory. In contrast, since the value response already captures the cumulative effect of the corrections, its magnitude should be evaluated over the initial state distribution.
To that end, we equip the spaces $\Pi$ and $\mathcal{V}$ of square-integrable policy and value perturbations with the weighted inner products
\begin{align}
    \left<d\pi_1, d\pi_2\right>_\Pi &\coloneqq \mathbb{E}_{s \sim \mu} \left[d\pi_1 (s)^\top W(s) d\pi_2(s)\right], \label{eq: action correction norm} \\
    \left<dV_1, dV_2\right>_\mathcal{V} &\coloneqq \mathbb{E}_{s \sim \rho} \left[w(s) dV_1 (s) dV_2(s)\right].
\end{align}
Here, $\mu$ is the state distribution of the reference-policy rollouts in the dataset, $\rho$ is the distribution of initial states.
The positive definite weight matrix $W(s)$ allows the user to assign different costs to action corrections across states and action directions, while the scalar weight $w(s) > 0$ can be used to specify the relative importance of value responses across initial states.
With the inner products defined above, $\mathcal{L}:\Pi\to\mathcal{V}$ is a linear operator between possibly infinite-dimensional Hilbert spaces $\Pi$ and $\mathcal{V}$.

To identify the direction of policy modification $d\pi$ that induces the largest change in the value function, we consider the following optimization problem: 
\begin{equation} \label{eq: norm ratio}
    \sigma \coloneqq \max_{d\pi \neq 0} \frac{\norm{\mathcal{L}d\pi}_\mathcal{V}}{\norm{d\pi}_\Pi},
\end{equation}
where the norms are the induced two-norms, i.e., $\norm{d\pi}_\Pi = \sqrt{\left<d\pi, d\pi\right>_\Pi}$ and $\norm{dV}_\mathcal{V} = \sqrt{\left<dV, dV\right>_\mathcal{V}}$. 
If the maximum in \autoref{eq: norm ratio} is attained at some $d\pi^\star\in\Pi$, then $\sigma$ is the principal singular value of $\mathcal{L}$.
Furthermore, if $\sigma > 0$, the normalized maximizer $u := d\pi^\star / \|d\pi^\star\|_\Pi$ and its normalized response $v := \mathcal{L}u / \|\mathcal{L}u\|_\mathcal{V}$ satisfy
\begin{equation} \label{eq: singular value relation}
    \mathcal{L} u = \sigma v, \qquad \mathcal{L}^* v = \sigma u,
\end{equation}
forming the principal singular pair $(v,u)$ of left and right singular functions\footnote{We intentionally reverse the usual $u$/$v$ notation of matrix SVD in order to reduce confusion, so that $u$ (\textit{right} singular function) represents input deviations while $v$ (\textit{left} singular function) represents value changes.}, where $\mathcal{L}^*$ is the adjoint of $\mathcal{L}$ under the associated inner products.

The principal action perturbation $u$ produces the largest first-order response in magnitude with respect to the metrics defined above, and $\sigma$ represents the performance gain along that direction.
Importantly, this optimal sensitivity gain can be achieved by a $d\pi^\star$ that improves the value everywhere, i.e., we can find $\sigma$, $u$, $v$ satisfying \autoref{eq: singular value relation} and $v(s) \geq 0$ for all $s \in \mathcal{S}$.
To see this, consider any $d\pi$ and let $d\pi'(s) = \operatorname{sign}(g(s)d\pi(s)) d\pi(s)$, where $g(s)$ is the advantage gradient from \autoref{eq: advantage gradient}. This choice of $d\pi'$ does not increase the intervention norm $\|d\pi\|_\Pi$, and
\begin{equation}
    (\mathcal{L} d\pi')(s) = \mathbb{E}^{\pi_r} \left[\sum_{t=0}^\infty \gamma^t \left|g(s_t) d\pi(s_t)\right| \middle|s_0=s\right],
\end{equation}
yielding $\|\mathcal{L} d\pi'\|_\mathcal{V} \geq \|\mathcal{L} d\pi\|_\mathcal{V}$. If $d\pi$ maximizes \autoref{eq: norm ratio}, then so does $d\pi'$ with $(\mathcal{L}d\pi')(s) \geq 0$ for all $s$.
Therefore, maximizing the magnitude of the response through \autoref{eq: norm ratio} is compatible with a nonnegative improvement everywhere.

PPR thus uses a principal right singular function $u$ satisfying $\mathcal{L}u \geq 0$ as the action correction field, i.e.,
\begin{equation}
    \Delta \pi (s) = \alpha u(s).
\end{equation}
Under proper normalization, the intervention effort is given as $|\alpha|$, and the resulting value can be approximated by
\begin{equation} \label{eq: Delta V prediction}
    \Delta V^{\alpha u} (s) = \alpha \sigma v(s) + o(\alpha).
\end{equation}
Once the principal singular mode is obtained, the user can adjust the intervention strength through $\alpha$, with a first-order prediction of the resulting value change from each initial state.

\subsection{Principal Singular Function Learning}

Direct model-based computation of the linear map $\mathcal{L}$ and its left and right singular functions is generally intractable, since both its domain and codomain are typically infinite-dimensional.
We therefore propose a data-driven learning framework for approximating the scaled principal singular functions of $\mathcal{L}$ using two neural networks, $u_\theta : \mathcal{S} \rightarrow \mathbb{R}^m$ and $v_\phi:\mathcal{S} \rightarrow \mathbb{R}$, where $\theta$ and $\phi$ denote the neural network parameters.
The following rank-one Neural SVD loss \cite{ryu2024operator} is minimized:
\begin{equation}
    \mathcal{J}(\theta, \phi) \coloneqq \|u_\theta\|_\Pi^2 \| v_\phi \|_\mathcal{V}^2 - 2\left<v_\phi, \mathcal{L} u_\theta \right>_\mathcal{V},
\end{equation}
through empirical data-driven estimations as detailed below.

Suppose a dataset $\mathcal{D}$ of reference trajectory rollouts $\tau = \{(s_t, a_{r,t})\}_{t=0}^\infty$ is available.
The squared norms are estimated by averaging over the visited states for $u_\theta$ and the initial states for $v_\phi$, respectively.
For the inner-product term $\left<v_\phi, \mathcal{L}u_\theta \right>_\mathcal{V}$, we use the following Monte Carlo estimate:
\begin{equation}
    \mathbb{E}_{\tau \sim \mathcal{D}}\left[w(s_0) v_\phi (s_0) \sum_{t=0}^\infty \gamma^t \widehat{g}_t u_\theta (s_t) \right],
\end{equation}
where $\widehat{g}_t$ is a data-driven estimate of $g(s_t)$ introduced in \autoref{eq: advantage gradient}.
For stochastic reference policies where the density function is known, one can employ the log-derivative trick \cite{williams1992simple} to obtain
\begin{equation} \label{eq: dA estimation}
    \widehat{g}_t = - \widehat{G}_t \cdot \frac{\partial}{\partial a}\log \pi_r (a_{r,t} | s_t)
\end{equation}
with $\widehat{G}_t = \sum_{k = 0}^\infty \gamma^{k} r(s_{t+k}, a_{r,t+k})$ estimating $Q(s_t, a_{r,t})$.
In case the density function is not available, a separate neural network can be trained to offer a direct estimate of the gradient $g(s_t)$.
After training, we obtain approximations of the normalized right and left singular functions through $\widehat{u} = u_\theta / \|u_\theta\|_\Pi$ and $\widehat{v} = v_\phi / \|v_\phi\|_\mathcal{V}$, as well as the singular value $\widehat\sigma = \|u_\theta\|_\Pi \|v_\phi\|_\mathcal{V}$.

The Monte Carlo estimate \autoref{eq: dA estimation} is theoretically unbiased, but might suffer from high variance. In order to reduce this issue, one can optionally employ a baseline $b(s_t)$ and replace $\widehat{G}_t$ with $\widehat{G}_t - b(s_t)$ in \autoref{eq: dA estimation}, where $b$ can be any function of state but is most effective when it is close to the value $V$.
Alternatively, a separate value network can be trained to approximate $V$ and used as a baseline for generalized advantage estimation \cite{schulman2016high}.

\subsection{Remarks}

\subsubsection{Gaussian Reference Policies}

Stochastic reference policies are often represented as state-conditioned Gaussian distributions. 
For Gaussian reference policies where $\pi_r(\cdot | s) = \mathcal{N}(\mu(s), \Sigma(s))$, a well-motivated choice is $W(s) = \Sigma(s)^{-1}$. This choice penalizes corrections along low-variance action directions more strongly, while allowing larger deviations along high-variance directions. The intervention metric can then reflect the relative action variability encoded in the reference policy. In particular, if the reference policy is optimized with entropy-like regularization, the covariance can effectively encode the local sensitivity of performance degradation along different directions.

\subsubsection{Deterministic Reference Policies}

If the reference policy returns a degenerate action distribution or is deterministic, the sensitivity $dV$ cannot be generally identified through exploration-free rollouts alone. One possible approach is to collect trajectories with small exploratory noise, usually Gaussian, and then apply the same Monte Carlo estimation to the resulting stochastic policy. 

\subsubsection{Multi-Objective Refinement}

In this work, we mainly consider a \textit{single} objective. However, users might also wish to refine several qualities simultaneously. To accommodate multiple, say $n$, objectives, one can consider training a principal direction for each objective, and adjusting the contributions of objective-specific refinements through a multi-dimensional knob $\alpha = (\alpha_1, \cdots, \alpha_n)$:
\begin{equation}
    \Delta \pi(s) = \alpha_1 u_1(s) + \cdots + \alpha_n u_n(s),
\end{equation}
where $u_i$ is the principal direction corresponding to the $i$-th objective. Multiple principal directions can be learned in parallel using a shared dataset of reference-policy rollouts.
However, it should be noted that these knobs are not necessarily mutually independent, and an adjustment towards a certain objective might affect other responses as well. If the desired improvements conflict, for example, simultaneously enhancing agility and stability, improving all of them might require significant deviation or be infeasible.

\section{Experiments}

We present preliminary experiment results evaluating PPR.
Through the experiments, we aim at answering the following questions, both in simulation and on hardware:
\begin{enumerate}[\bf Q1. ]
    \item Does the first-order refinement direction remain effective at magnitudes large enough to produce meaningful behavioral changes?
    \item What tradeoffs does PPR achieve, and how well is the original performance retained?
\end{enumerate}

\subsection{Setup}

\begin{figure}
    \centering
    \includegraphics[width=\linewidth]{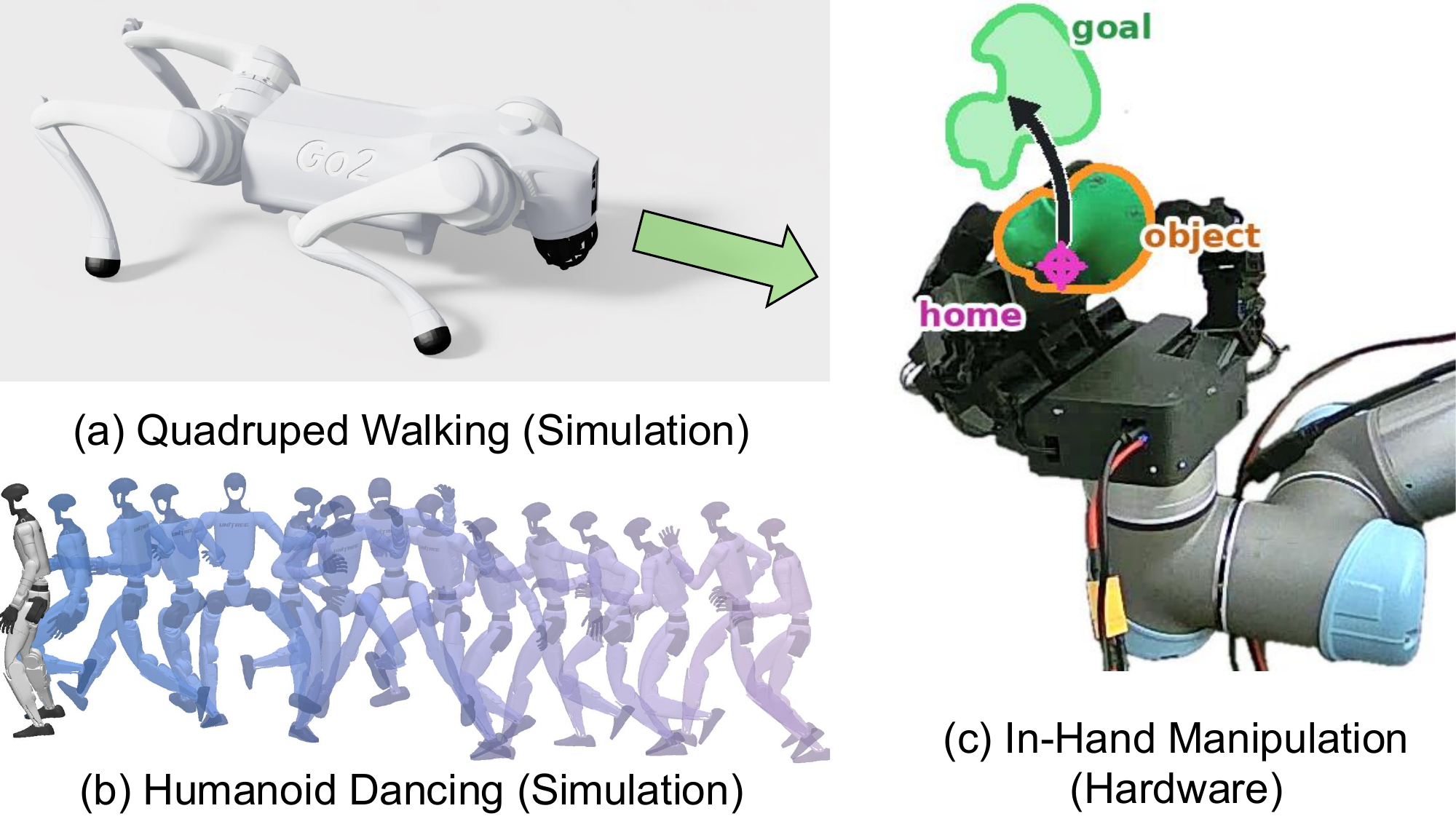}
    \vspace{-1em}
    \caption{Experimental environments.}
    \vspace{-1em}
    \label{fig: environments}
\end{figure}

We consider three settings in which a competent pretrained policy already performs its original task. The experiment settings are detailed below.

\begin{enumerate}[(a)]

\item \textbf{Quadruped Walking} (Simulation, \autoref{fig: environments} (a))

First, we test PPR on a quadruped robot walking policy pretrained via PPO \cite{schulman2017proximal} that tracks the commanded planar velocities and yaw rates.
We specify the torso height as the refinement reward.

\item \textbf{Humanoid Dancing} (Simulation, \autoref{fig: environments} (b))

Next, we consider a humanoid in simulation that executes a nominal whole-body policy trained with SuperMimic \cite{liao2026supermimic} to track a dancing motion. The refinement reward penalizes the linear velocity of the torso, so that the robot reduces its translation while retaining other dancing features such as arm movement.

\item \textbf{In-Hand Manipulation} (Hardware, \autoref{fig: environments} (c))

Finally, we test PPR in a dexterous in-hand object (rubber duck) pose reaching task for a LEAP hand \cite{shaw2023leaphand}. The policy is trained using PPO for sequentially given object goal poses, following \cite{chuang2026dexterous}. Two objectives are considered: (1) \textit{home position}, which penalizes the distance of the object from a predefined home position associated with a comfortable grasp, and (2) \textit{object speed}, which penalizes fast translational and rotational object motion. The associated scaling factors are denoted by $\alpha_\mathrm{Home}$ and $\alpha_\mathrm{Speed}$, respectively.

\end{enumerate}

In order to answer \textbf{Q1}, for each refinement objective, we examine the mean improvement in the objective $\mathbb{E}_{s \sim \rho}[\Delta V^{\alpha u}(s)]$ as a function of $\alpha$ over a sufficiently wide range, compare with the prediction \autoref{eq: Delta V prediction}, and qualitatively examine the corresponding behavioral changes.

For \textbf{Q2}, we relate the mean objective improvement to intervention effort and the original task performance.
In simulation experiments, we compare with two residual RL \cite{johannink2019residual} approaches: online residual RL with PPO \cite{schulman2017proximal} and offline residual RL with Implicit Q Learning (IQL) \cite{kostrikov2022offline}. These residual RL baselines are trained with the reward $r(s, a) - \beta \|a - a_r\|^2$, where $r(\cdot, \cdot)$ is the refinement objective reward, $\beta \geq 0$ is the regularization weight determining the balance between correction and improvement sought during training, and $\|a - a_r\|^2$ measures the magnitude of intervention.
Since online residual RL has access to additional environment interactions unavailable to PPR, we include it as a reference for the tradeoffs achievable under more favorable training conditions.

\subsection{Results}

\subsubsection{Behavioral Improvements}

\begin{figure}
    \centering
    \includegraphics[width=\linewidth]{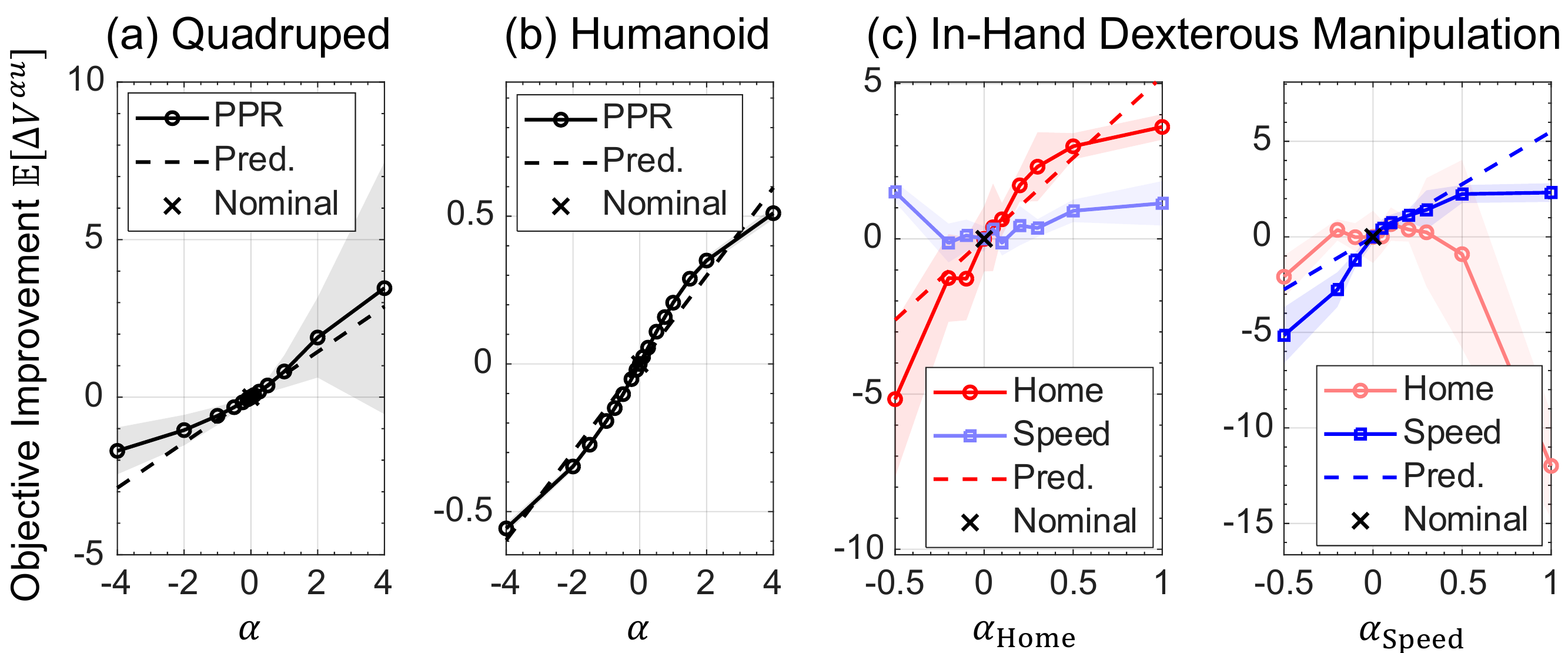}
    \vspace{-1em}
    \caption{Mean objective improvements as functions of $\alpha$, compared to their first-order predictions given by \autoref{eq: Delta V prediction}. For the last two plots, while one knob is being adjusted, the other knob is fixed at zero. Refinement toward one objective also affects the value of the other. Shaded regions correspond to the standard deviation of the objective improvement over the initial state distribution.}
    \vspace{-0.5em}
    \label{fig: behavioral improvements}
\end{figure}

\autoref{fig: behavioral improvements} shows the measured mean objective improvement $\mathbb{E}_{s \sim \rho} [\Delta V^{\alpha u}(s)]$ as $\alpha$ varies, together with the first-order prediction $\alpha \sigma \mathbb{E}_{s \sim \rho} [v(s)]$ given by \autoref{eq: Delta V prediction}. 
The measured responses closely match the linear predictions near $\alpha = 0$ but deviate from them at larger interventions due to the nonlinear higher-order effects.

Despite the nonlinearity, the learned directions remain effective over a practically useful range of refinement strengths.
For the quadruped, PPR increased up to 9.1 \% in mean torso height while retaining most of its walking maneuver. 
In the humanoid simulation, adjusting $\alpha$ reduced the mean torso speed by up to 19.2 \% without causing the robot to fall. In in-hand manipulation, PPR yielded up to 53 \% closer mean distance to the target home position for the \textit{home position} objective, and up to 67 \% and 72 \% reduction in the object's translational and rotational speeds, respectively.
Qualitatively, these behavioral changes are clearly visible and can empirically answer \textbf{Q1}.

\subsubsection{Refinement Tradeoffs}

\begin{figure}
    \centering
    \includegraphics[width=\linewidth, page=1]{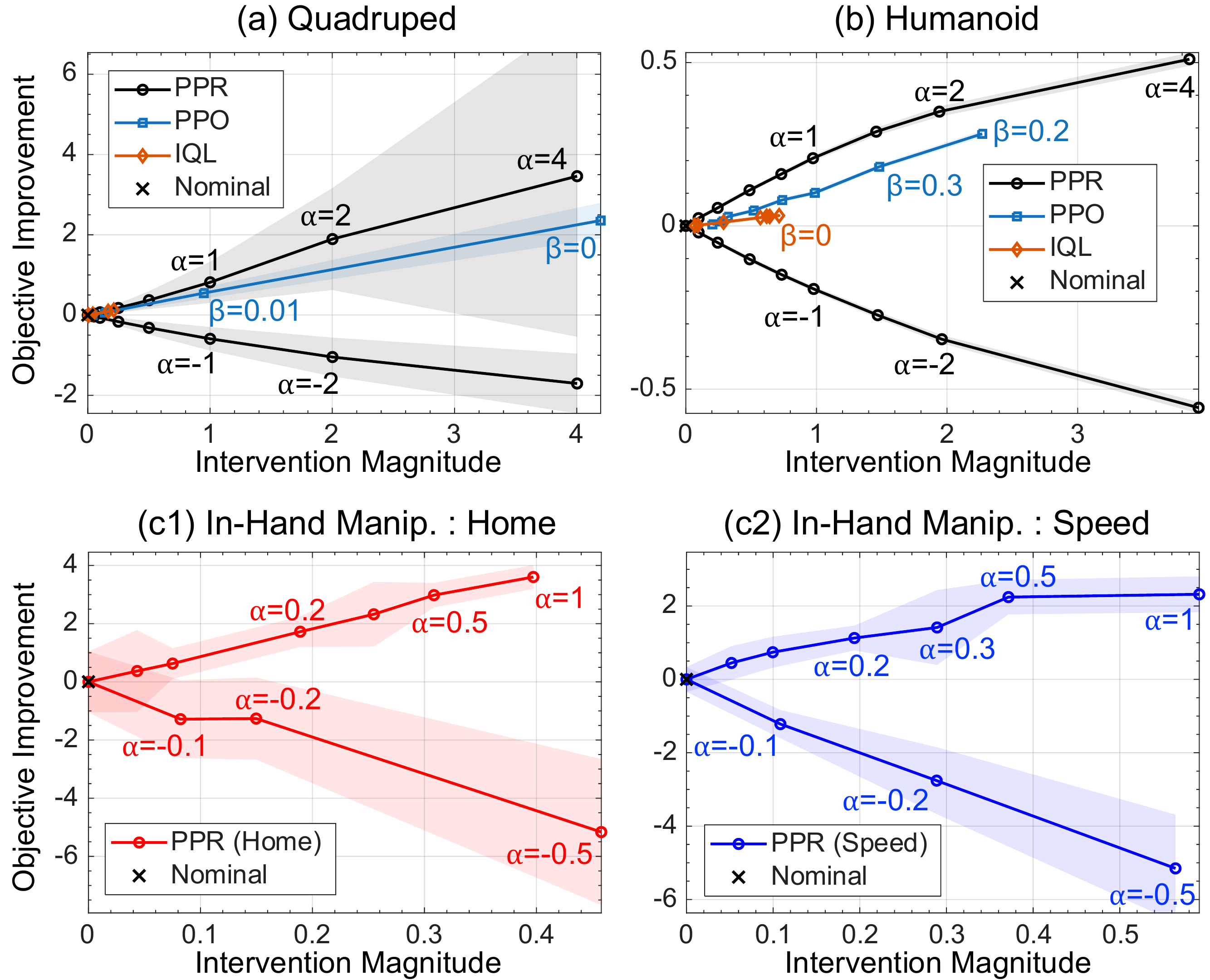}
    \vspace{-1em}
    \caption{Tradeoffs between intervention magnitude and objective improvement. PPR is evaluated at different scaling factors including negative values. Each residual RL result corresponds to a different regularization weight $\beta$. Shaded regions correspond to the standard deviation of the objective improvement over the initial state distribution.}
    \label{fig: intervention-improvement}
\end{figure}

\begin{figure}
    \centering
    \includegraphics[width=\linewidth, page=2]{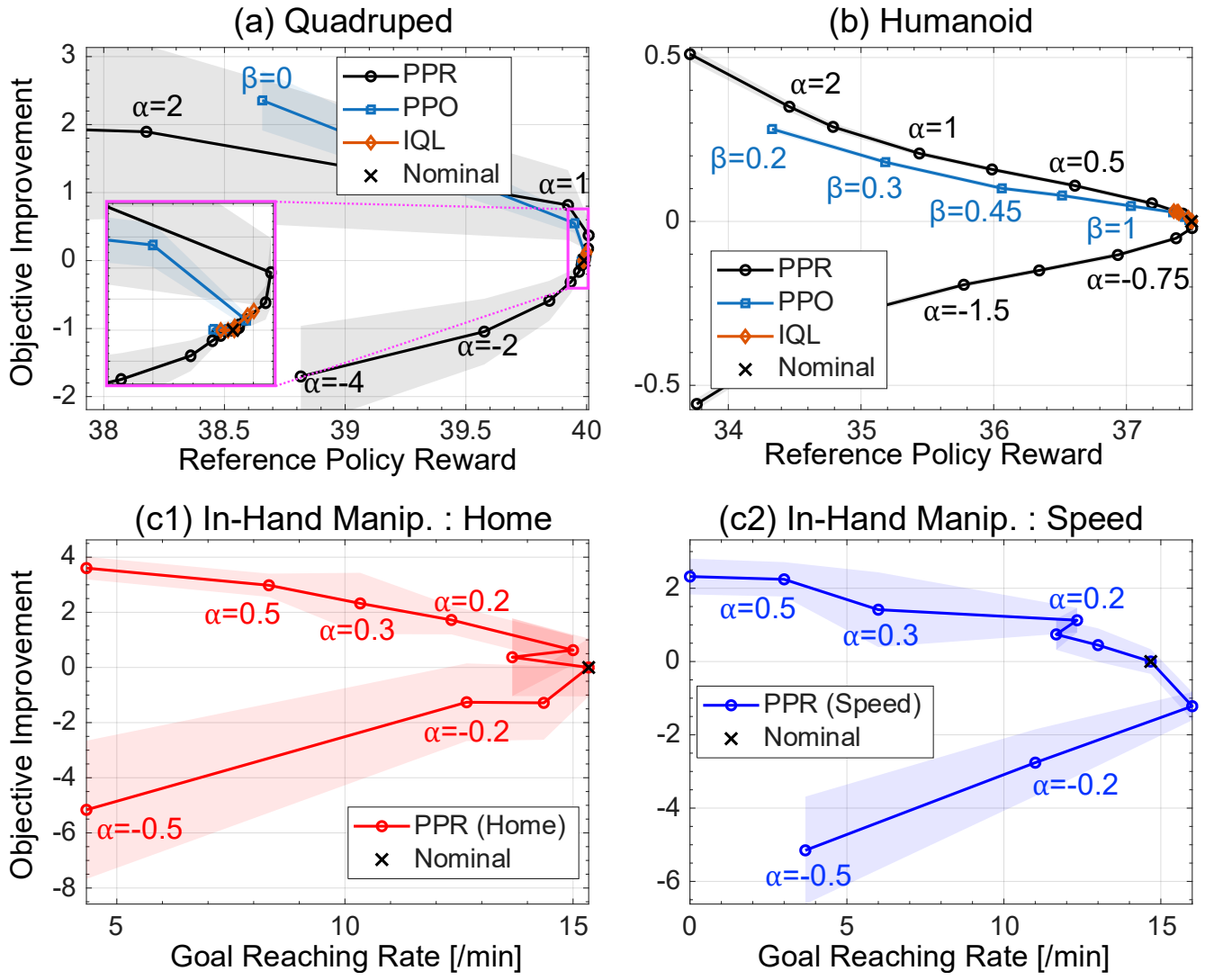}
    \vspace{-1em}
    \caption{Tradeoffs between original task performance and objective improvement. Task performance is measured by the return under the original training reward for locomotion tasks and by the goal-reaching frequency for in-hand manipulation. Shaded regions correspond to the standard deviation of the objective improvement over the initial state distribution.}
    \vspace{-0.5em}
    \label{fig: performance-objective}
\end{figure}

\autoref{fig: intervention-improvement} and \autoref{fig: performance-objective} show the tradeoffs of objective improvement against intervention effort and original task performance, respectively.
For simulated environments, performance is measured using the reward term used to train the reference policy. For in-hand manipulation, it is measured through the number of goals reached per minute.
In simulation, PPR achieves more favorable tradeoffs than offline residual RL, which yields only small action corrections even with $\beta = 0$, likely due to the limited coverage of nominal-policy rollouts.
Moreover, despite relying only on nominal-policy rollouts, PPR achieves tradeoffs comparable to those of online residual RL over a range of intervention magnitudes, and even outperforms it at small interventions in some cases.
Original task performance degrades as the intervention magnitude increases. However, qualitative observations show that the original intended motions are largely retained in all settings.
In the in-hand manipulation experiment, for example, the hand retains its goal-reaching motions, although goals far from home often remain unreached under \textit{home position} and goal reaching takes longer under \textit{object speed}.

\section{Conclusion}

This work presents \textbf{P}rincipal \textbf{P}olicy \textbf{R}efinement, a framework for efficient and adjustable refinement of pretrained robot policies. 
PPR identifies a direction of maximum first-order refinement efficiency through the principal singular mode of the policy-to-value sensitivity operator, and approximates it from nominal-policy rollouts.
The learned direction is scaled to form a residual policy, allowing users to adjust the degree of refinement at deployment without retraining.
Preliminary experiments show that the learned directions remain effective beyond the infinitesimal regime and achieve favorable intervention-improvement tradeoffs, while largely retaining the useful features of the original pretrained policy.
While they primarily evaluate mean objective improvement, we hypothesize that shaping the metrics can enable efficient and predictable refinements tailored to more diverse user preferences, e.g., prioritizing improvements from particular initial states. We plan to test this hypothesis in the extension.

\section*{Acknowledgments}
This work was supported by the US National Science Foundation's Safe Learning Enabled Systems program.


\bibliographystyle{plainnat}
\bibliography{references}

\end{document}